\documentclass[conference,review]{IEEEtran}
\IEEEoverridecommandlockouts
\def\methodname{\texttt{DetVIB}}
\newcommand{\multicomments}[1]{}
\usepackage{cite}
\usepackage{amsmath,amssymb,amsfonts}
\usepackage{algorithmic}
\usepackage{graphicx}
\usepackage{textcomp}
\usepackage{xcolor}
\usepackage{subcaption}
\usepackage{hyperref}
\def\BibTeX{{\rm B\kern-.05em{\sc i\kern-.025em b}\kern-.08em
    T\kern-.1667em\lower.7ex\hbox{E}\kern-.125emX}}
\begin{document}
\makeatletter
\def\ps@IEEEtitlepagestyle{%
  \def\@oddfoot{\mycopyrightnotice}%
  \def\@evenfoot{}%
}
\def\mycopyrightnotice{%
  {\footnotesize 979-8-3195-3697-6/26/31.00~\copyright~2026 IEEE\hfill}
  \gdef\mycopyrightnotice{}%
}
\makeatother
\title{DetVIB: Task-Aware Pruning via Variational Information Bottleneck for Object Detection
}

\author{
\IEEEauthorblockN{1\textsuperscript{st} Nidhal Eddine Chenni}
\IEEEauthorblockA{\textit{SnT, University of Luxembourg}\\
nidhal.chenni@uni.lu}
\\
\IEEEauthorblockN{3\textsuperscript{rd} Anis Kacem}
\IEEEauthorblockA{\textit{SnT, University of Luxembourg}\\
anis.kacem@uni.lu}
\and
\IEEEauthorblockN{2\textsuperscript{nd} Peyman Rostami}
\IEEEauthorblockA{\textit{SnT, University of Luxembourg}\\
peyman.rostami@uni.lu}
\\
\IEEEauthorblockN{4\textsuperscript{th} Djamila Aouada}
\IEEEauthorblockA{\textit{SnT, University of Luxembourg}\\
djamila.aouada@uni.lu}
}
\maketitle

\begin{abstract}
Modern object detectors achieve strong accuracy by relying on large backbones and computationally expensive prediction heads, which limit their practical deployment, particularly on resource-constrained devices. While structured pruning offers a promising remedy, many existing approaches learn sparsity in the context of image classification and transfer it to detection, despite object detection being inherently multi-task and requiring the preservation of information for both holistic image-level category recognition and precise pixel-level spatial localization during pruning. In this paper, we propose \methodname, a Variational Information Bottleneck (VIB) framework for compressing object detectors. Rather than assigning deterministic importance scores to prunable units, \methodname~\ learns probabilistic saliency distributions through stochastic multiplicative variables. The employed optimization strategy balances the detector training loss with a tractable information-theoretic regularizer that encourages the removal of units encoding irrelevant information to the object detection task. The learned signal-to-noise ratio of each stochastic variable is then used as pruning criterion to allow for removing units that carry little useful information for the detection task. Experiments on single-stage detectors and transformer-based ones show that directly optimizing the information bottleneck for object detection yields a favorable mAP--FLOPs trade-off.
\end{abstract}

\vspace{-0.2cm}
\section{Introduction}
\vspace{-0.1cm}
Deep neural networks have become the dominant paradigm for object
detection, enabling accurate recognition and localization of objects in
complex visual scenes. Representative detectors, including single-stage architectures such as SSD~\cite{liu2016ssd} and transformer-based detectors such as DETR~\cite{carion2020end}, are often computationally heavy. Despite their strong performance, these models require a large number of floating-point operations (FLOPs) and parameters, making their deployment challenging on edge devices and in real-time applications. Reducing the computational cost of object detectors while preserving detection accuracy is therefore an important practical problem.

Among various compression techniques \cite{ousalah2025fpg,sinha2024multi,sinha2024hardware}, structured model pruning has been widely studied as an effective approach to reduce model complexity~\cite{rostami2025information}. By removing channels, neurons, or other hardware-friendly units from a pretrained model, structured pruning produces compact architectures that inherit the optimized weights of the original network, enable exploration of sub-networks with diverse efficiency--accuracy trade-offs, and offers practical acceleration without requiring specialized sparse computation libraries~\cite{he2017channel}.

However, a large part of the pruning literature \cite{dai2018compressing,rostami2025information} is developed and evaluated primarily on image classification. A common practice is to prune a backbone on a classification dataset and then reuse the resulting architecture for downstream tasks such as object detection. Although such transfer can be effective, it is not necessarily optimal for detection, where the network must preserve information not only for object category prediction but also for bounding-box regression, spatial localization, and multi-object reasoning. This distinction is particularly highlighted because the importance of prunable units can change from classification to detection. A prunable unit that is less useful for image-level classification may still encode spatial or boundary information that is important for localization. Conversely, a unit that helps classify a dominant object in an image may be less useful when the detector must separate multiple objects at different scales. Therefore, compression methods that determine the saliency solely from classification objectives \cite{rostami2025information}, weight magnitudes \cite{huang2018learning}, or local reconstruction errors \cite{he2017channel} may remove units encoding valuable information for the detection task.

In this work, we address this problem by evaluating the saliency of prunable units directly based on the usefulness of their information content to the object detection task. We adopt the Variational Information Bottleneck (VIB)~\cite{tishby2000information,alemi2016deep} to guide the detector compression process towards preserving information relevant to the object detection task. More precisely, we first associate the saliency of each prunable unit with a multiplicative stochastic variable whose distribution is controlled by trainable parameters. Then, under the supervision of the mentioned VIB paradigm, the signal to noise ratio of a saliency variable is used as a metric to determine the relevance of its corresponding unit to the object detection task. The main contributions of this paper are summarized as follows:

\begin{itemize}
    \item We propose \methodname, a structured pruning framework 
    that applies the Variational Information Bottleneck directly 
    under the object detection objective.
    
    \item We extend VIB-guided pruning to hybrid CNN--Transformer 
    detectors by jointly compressing convolutional channels and 
    Transformer spatial token dimensions.
    
    \item Experiments show that \methodname~consistently outperforms transfer-pruned and detection baselines at comparable compression ratios.
\end{itemize}

The remainder of this paper is organized as follows. Sec. \ref{sec:related} reviews related works, Sec. \ref{sec:method} presents the methodology, Sec. \ref{sec:exp} describes the experimental setup and reports results and Sec. \ref{sec:conslusion} concludes the paper.

\section{Related Work}
\label{sec:related}

\textit{A. Structured Pruning:} Structured Pruning reduces model complexity by removing units such as channels, filters, or layers from pretrained networks, resulting in compact architectures that accelerate inference without requiring specialized sparse computation libraries. A central challenge is determining which units to remove, early methods assign saliency scores based on weight norms \cite{huang2018learning} or gradient-based measures \cite{molchanov2019importance}, while others minimize the reconstruction error of feature activations after pruning \cite{he2017channel} or explicitly model inter-layer dependencies through graph-based formulations \cite{fang2023depgraph}. A parallel line of work learns sparsity by imposing regularizers on channel scaling factors jointly with the task loss, removing the need for a separate scoring step \cite{liu2017learning}. While effective, these criteria are largely heuristic and do not explicitly reason about the information content of each unit with respect to the task. The Information Bottleneck (IB) principle addresses this by formalizing compression as an explicit trade-off between retaining task-relevant information and discarding redundant representations. Dai et al. applied IB to channel pruning by associating each channel with a stochastic multiplicative variable and deriving a tractable variational upper bound on the compression term. Rostami et al. \cite{rostami2025information} extended this framework to architectures with structurally coupled channels such as ResNets, showing favorable results against other structured pruning criteria. Both works, however, are limited to image classification, leaving IB-guided pruning under a multi-task objective such as object detection entirely unexplored.

\textit{B. Pruning for Object Detection:} Unlike image classification, object detection requires a network to simultaneously predict object categories and regress bounding-box coordinates, making it a fundamentally more demanding task in terms of the information that must be preserved during compression. A common practice, denoted transfer pruning \cite{rostami2025information}, consists of pruning a backbone on a classification dataset and reusing the resulting architecture for detection. While computationally convenient, this strategy optimizes for the wrong objective and may discard channels encoding spatial or boundary information that is irrelevant for classification but critical for localization. Dedicated detection pruning methods remain scarce; HALP~\cite{shen2022structural} formulates SSD~\cite{liu2016ssd} pruning as a latency-saliency knapsack problem and stands as one of the few approaches that directly targets detection efficiency, yet it relies on hand-crafted saliency estimates and remains limited to CNN-based architectures. Meanwhile, Transformer-based detectors have become the dominant paradigm for high-performance detection, DETR~\cite{carion2020end} replaced anchor boxes and non-maximum suppression with an end-to-end set-prediction formulation, with subsequent works consistently improving accuracy and convergence. The computational cost of the Transformer encoder–decoder, however, remains a practical bottleneck for edge deployment, and structured pruning of Transformer components within detection frameworks has received little attention. Liu et al.~\cite{liu2024revisiting} revisited token pruning specifically for object detection and instance segmentation, but a principled, task-aware compression method applicable to both CNN and Transformer-based detectors has not been proposed. \methodname~addresses both gaps: it applies VIB-guided pruning directly under the detection objective for CNN-based SSD, and extends it to jointly compress the CNN backbone and Transformer token dimension in DETR.
\section{Methodology}
\vspace{-0.1cm}
\label{sec:method}
\begin{figure*}[t]
  \centering
  \includegraphics[width=0.9\linewidth]{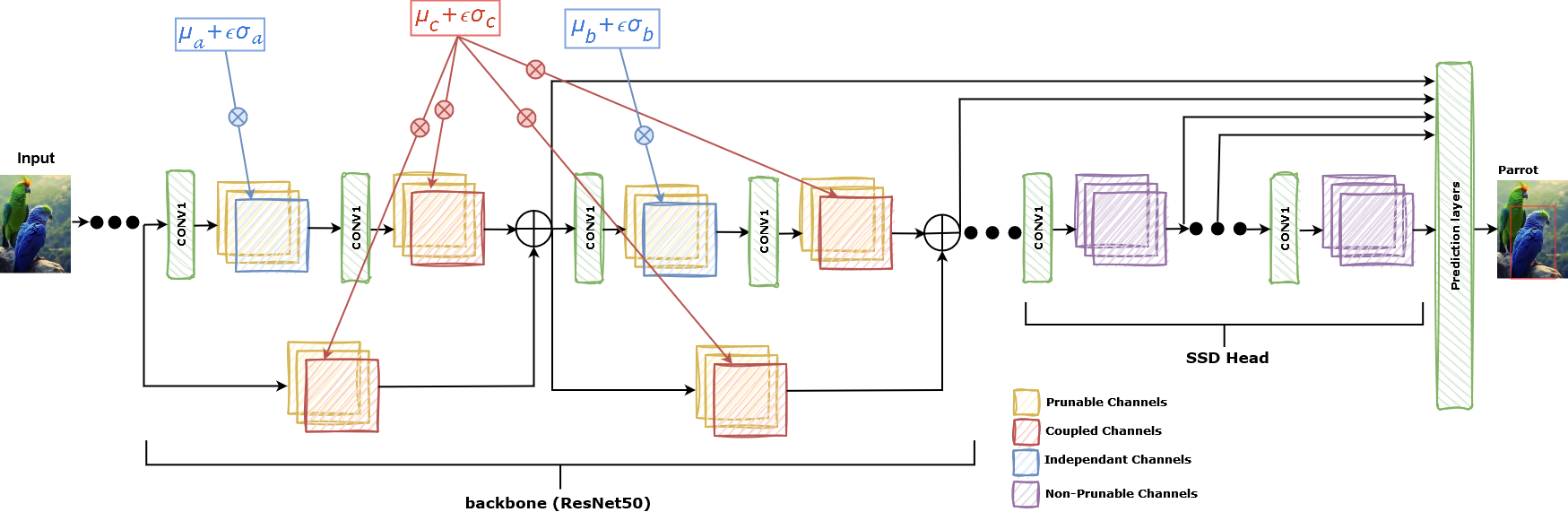}
  \caption{
  Overview of the proposed IB-based pruning framework. Prunable
  units are modulated by stochastic saliency variables
  $\mu_s+\epsilon\sigma_s$. The same variable is shared when multiple units  must be removed jointly to preserve the detector computation graph.
  }
  \label{fig:ssd_form}
  \vspace{-0.3cm}
\end{figure*}
\subsection{Unified VIB Pruning Module}
\vspace{-0.1cm}
\label{subsec:unified_vib}

In this section, we describe the pruning module employed to enable the compression of detector architectures. Let $\{\mathbf{h}_{s}\}_{s=1}^{S}$ denote the set of prunable
representations (e.g., channels in a CNN). Our goal is to remove the items in this set that carry little useful
information for object detection, while preserving the useful ones. We formulate this through the Information Bottleneck (IB)
principle~\cite{tishby2000information,alemi2016deep}:
\vspace{-0.18cm}
\begin{equation}
    \min
    \sum_{s=1}^{S}
    \left[
    \beta I(\tilde{\mathbf{h}}_{s};X)
    -
    I(\tilde{\mathbf{h}}_{s};Y)
    \right],
    \label{eq:ib}
    \vspace{-0.1cm}
\end{equation}

where $X$ is the input image, $Y$ denotes the detection output,
$\tilde{\mathbf{h}}_{s}$ is the bottlenecked representation of the
$s$-th prunable unit, and $I(\cdot;\cdot)$ denotes mutual information.
The first term, referred to as the compression term, removes the information that unit $s$ receives from
the input $X$, while the second term, referred to as the task-fidelity term, prevents discarding the information in that unit which remains useful for the detection output $Y$.
To enable compression, the bottlenecked representation is formed by multiplying each prunable representation by a stochastic saliency variable:
\vspace{-0.1cm}
\begin{equation}
    \tilde{\mathbf{h}}_{s}=Z_s\mathbf{h}_{s},
    \qquad
    Z_s=\mu_s+\sigma_s\epsilon,\quad
    \epsilon\sim\mathcal{N}(0,1),
    \label{eq:stochastic_gate}
\end{equation}
where $\mu_s$ and $\sigma_s$ are trainable parameters. If $Z_s$ approaches
zero, the corresponding representation $h_s$ gets masked out, essentially being pruned from the model.

Directly computing the mutual information terms in Eq.~\eqref{eq:ib} is intractable. Therefore, Following~\cite{rostami2025information,dai2018compressing}, the task-fidelity term is replaced by the detection loss, and for the compression term, the variational upperbound approximation is used as 
\begin{equation}
    \mathcal{R}_{s}
    =
    \log\left(1+{\mu_s^2}/{\sigma_s^2}\right).
    \label{eq:vib_reg}
\end{equation}
Hence, the final IB-based compression objective is given by
\begin{equation}
    \mathcal{L}
    =
    \mathcal{L}_{\mathrm{det}}
    +
    \lambda
    \sum_{s=1}^{S}
    \log\left(1+{\mu_s^2}/{\sigma_s^2}\right),
    \label{eq:final_loss}
\end{equation}
where $\mathcal{L}_{\mathrm{det}}$ is the detector-specific training loss and 
$\lambda$ controls the compression--accuracy trade-off. 

In the training objective in Eq.~\eqref{eq:final_loss}, the signal-to-noise ratio of each stochastic variable
can be used as the saliency score:
\begin{equation}
    \alpha_s={\mu_s^2}/{\sigma_s^2}.
    \label{eq:snr}
\end{equation}

Since the regularizer in Eq.~\eqref{eq:final_loss} is a monotonic function
of $\alpha_s$, minimizing it encourages uninformative units to have low
signal-to-noise ratios. Therefore, a unit $s$ is pruned when $\alpha_s\approx0$. From the IB perspective, such a low signal-to-noise
ratio indicates that the unit mainly carries redundant or task-irrelevant
information and can therefore be removed from the final architecture.

In the following, we elaborate on the integration of the discussed IB-based pruning module into the single-stage SSD and the Transformer-based DETR as representative object detection architectures:


\subsection{DetVIB for SSD}
\label{subsec:ssd}

As illustrated in Fig.~\ref{fig:ssd_form}, $(\mu, \sigma)$-para\-me\-trised
stochastic variables modulate every prunable channel in the ResNet
backbone. Channels linked by residual skip
connections, whose dimensions must stay aligned for the element-wise
addition to remain valid, share a single $(\mu_s, \sigma_s)$ pair so
that they are always pruned together. The SSD prediction head is kept uncompressed as it is computationally
lightweight, and its inputs are implicitly reduced whenever a backbone
channel is removed. Following IB and its variational approximation, the training objective of the SSD model is given by

\vspace{-0.2cm}
\begin{equation}
  \mathcal{L}^{\text{SSD}}
  = \underbrace{\mathcal{L}_{\text{loc}} + \mathcal{L}_{\text{conf}}}_{\text{SSD detection loss}}
  + \;\lambda \sum_{s=1}^{S}
    \log\!\left(1 + {\mu_s^2}/{\sigma_s^2}\right),
  \label{eq:detvib_ssd}
\end{equation}
where $\mathcal{L}_{\text{loc}}$ is the Smooth-$\ell_1$ bounding-box
regression loss, $\mathcal{L}_{\text{conf}}$ the softmax confidence
loss, and $\lambda > 0$ controls the compression--accuracy trade-off.
When optimizing for this IB driven objective, the signal-to-noise ratio $\alpha_s = \mu_s^2 /
\sigma_s^2$ of each stochastic variable reflects the relevance of the
corresponding channel \emph{to the object detection task}. Unlike transfer pruning \cite{rostami2025information}, which selects units using only classification supervision before reusing the pruned backbone for detection, our formulation bases pruning directly on the usefulness of each unit's
encoded information to the detection task. This is important since
detection requires not only object-category prediction but also spatial
localization, and transfer pruning may discard units carrying such
detection-relevant information.

\subsection{DetVIB for DETR}
\label{subsec:detr}

Unlike SSD, where the detection head is lightweight, DETR introduces
a fundamentally different challenge: both the CNN backbone and the
Transformer encoder--decoder are computationally heavy, so meaningful efficiency gains require compressing both
components simultaneously.

\begin{figure}[h]
\vspace{-0.15cm}
  \centering
  \includegraphics[width=0.9\linewidth]{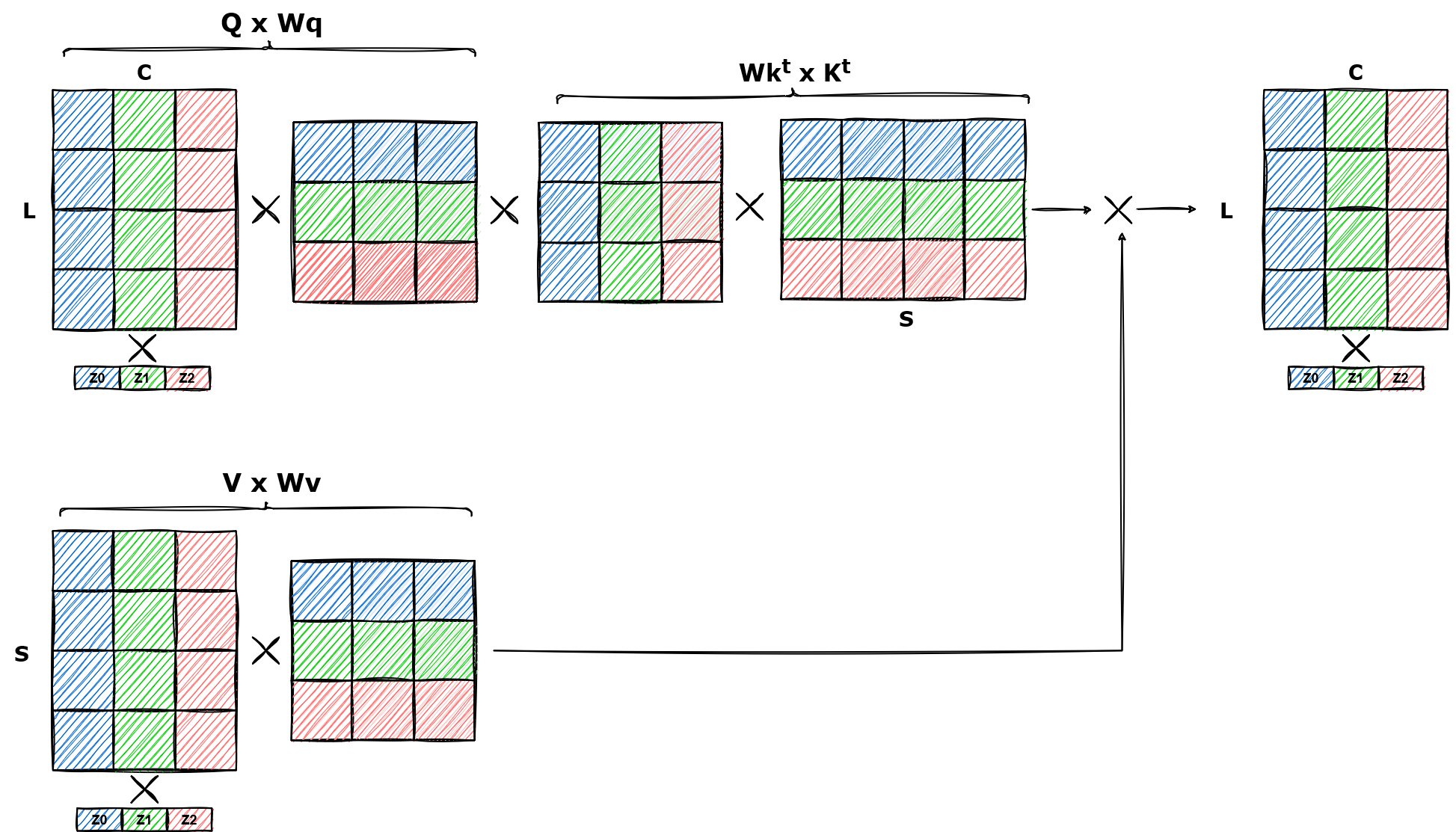}
  \caption{\methodname's Parametric configuration of Attention block}
  \label{fig:attn_form}
  \vspace{-0.4cm}
\end{figure}

Backbone channels are compressed with the same $(\mu, \sigma)$-parametrisation
described in Sec.~\ref{subsec:ssd}. The key challenge lies in the structural coupling between
backbone channels and Transformer spatial tokens.
After the final convolutional layer, the backbone feature map
$\mathbf{F} \in \mathbb{R}^{d \times H \times W}$ is projected to
Transformer dimension $d$ and flattened into $N = H \times W$ tokens
$\mathcal{T} = \{t_i\}_{i=1}^N$, where each
$t_i = [f_i^1, f_i^2, \dots, f_i^d]^{\top}$ aggregates the
channel-wise backbone activations at spatial location $i$.
Consequently, pruning a backbone channel zeros an entire dimension
across \emph{all} $N$ tokens simultaneously, reducing the effective
information content of every token in proportion to the compression
ratio (Fig.~\ref{fig:attn_form}).
\methodname~exploits this coupling explicitly: backbone channel pruning
progressively degrades the representational capacity of tokens
corresponding to task-irrelevant regions (e.g.,\ uniform background in
spacecraft imagery), making them natural candidates for subsequent
token-level removal.
Building on this coupling, we introduce additional saliency variables 
directly over the spatial (token) dimension of the Transformer. Shared variables
$Z_{\text{shared}}$ modulate the attention output for jointly
uninformative token groups, while independent variables
$Z_{\text{indep}}$ are applied to the intermediate linear projections
within each attention layer.

To allow independent control of compression pressure across both the backbone and the transformer head, we use separate compression coefficients
$\lambda_b$ (backbone) and $\lambda_t$ (Transformer):
\begin{equation}
  \begin{aligned}
    \mathcal{L}^{\text{DETR}}
    &= \underbrace{
        \sum_{i=1}^{N}\!\left[
          \mathcal{L}_{\text{cls}}(y_i, \hat{y}_i)
          + \mathcal{L}_{\text{box}}(b_i, \hat{b}_i)
        \right]
      }_{\text{DETR detection loss}} \\[6pt]
    &\quad + \;\lambda_b \sum_{s \in \mathcal{B}} \log\!\left(1 + \frac{\mu_s^2}{\sigma_s^2}\right)
      + \;\lambda_t \sum_{s \in \mathcal{T}} \log\!\left(1 + \frac{\mu_s^2}{\sigma_s^2}\right),
  \end{aligned}
  \label{eq:detvib_detr}
\end{equation}
where $\mathcal{B}$ and $\mathcal{T}$ index backbone channels and
Transformer tokens respectively, and the detection loss follows the
Hungarian-matching bipartite formulation of~\cite{carion2020end}. Setting $\lambda_b \gg \lambda_t$ yields \textbf{\methodname-BF},
which concentrates compression on the backbone, while
$\lambda_t \gg \lambda_b$ gives \textbf{\methodname-TF}, emphasizing more compression on the transformer head.

\section{Experiments}
\label{sec:exp}

\subsection{Datasets}
\label{subsec:datasets}

\textbf{PASCAL VOC.} A standard object detection benchmark~\cite{everingham2010pascal} covering 20 object
categories across naturalistic multi-object scenes with rich background
variation and scale changes.
Following the ``07+12'' protocol of~\cite{shen2022structural,rostami2025information},
we train on the union of VOC 2007 and VOC 2012 \texttt{trainval} sets
and evaluate on the VOC 2007 \texttt{test} set.

\textbf{SPARK.} A spacecraft imagery dataset \cite{rathinam2022spark} providing detection annotations
for satellites against dark space or Earth-limb backgrounds. Its visual simplicity, with a single object and low background clutter,  makes it
a complementary testbed in which Transformer tokens corresponding to background regions are expected to be highly redundant, providing additional insight into the behaviour of the Transformer pruning component.

\subsection{Evaluation Metrics}
\label{subsec:metrics}
\begin{itemize}
    \item \textbf{mAP}: mean Average Precision at IoU $= 0.5$, measuring
          detection accuracy.
    \item \textbf{GFLOPs}: average floating-point operations per image, measuring inference cost.
    \item \textbf{Parameters (M)}: total parameter count.
\end{itemize}

\subsection{Implementation Details}
\label{subsec:impl}

All models are implemented in PyTorch. SSD uses a
ResNet-50 backbone pre-trained on ImageNet. DETR is initialised from COCO pre-trained weights to avoid the costly training-from-scratch regime. Training proceeds in two phases: a \textbf{pruning phase}, where the task
loss and VIB regulariser are jointly optimised, followed by a \textbf{fine-tuning phase},
where saliency parameters are frozen and only detection weights are updated to recover accuracy. The compression factor $\lambda$ is the primary compression hyperparameter.
For SSD, we report two variants (-A and -B) obtained with
increasing $\lambda$ to explore different efficiency--accuracy trade-offs.
For DETR, two independent factors $\lambda_b$ and $\lambda_t$ control the
backbone and Transformer compression terms separately, yielding a backbone-focused variant (\methodname-Bf, $\lambda_b \gg \lambda_t$) and a
Transformer-focused variant (\methodname-Tf, $\lambda_t \gg
\lambda_b$).

\subsection{DetVIB for SSD}
\label{subsec:res_ssd}

Table~\ref{tab:ssd_vib} reports results for the unpruned ResNet-50-SSD
baseline, HALP~\cite{shen2022structural}, and transfer-pruned backbones
from~\cite{rostami2025information} (ITPCC-A/B/C), which were pruned on
ImageNet classification and plugged into SSD without any detection-aware
supervision. This set of baselines is central to our evaluation as it
directly isolates the gain attributable to pruning under the detection
objective rather than a classification surrogate.

At comparable FLOPs reductions, \methodname~consistently outperforms its transfer-pruned counterparts. For SSD300, \methodname-A achieves 78.71 mAP against 77.06 for ITPCC-B at the same compression level with 5.9M fewer parameters, and \methodname-B outperforms ITPCC-C by 2.33 mAP at comparable FLOPs while reducing parameters by an additional 16.8\%. These gains confirm the core motivation of this work, channels identified redundant under a classification objective may still encode spatial or boundary information critical for localisation and multi-object detection, which transfer pruning
cannot account for. On SSD512, \methodname~achieves 81.43 mAP, surpassing the unpruned baseline and outperforming HALP~\cite{shen2022structural} by $\sim$4 mAP at 5.6 fewer GFLOPs, while also improving upon all ITPCC transfer variants at a significantly higher compression ratio.
\begin{table}[h]
\scriptsize
\centering

\caption{\methodname~\ pruning results on SSD for VOC Dataset.}
\label{tab:ssd_vib}
\setlength{\tabcolsep}{2pt}
\begin{tabular}{lccccc}
\hline\hline
Model & mAP(\%)$\uparrow$ & GFLOP$\downarrow$ & $\Delta$GFLOP(\%)$\uparrow$ & Param(M)$\downarrow$ & $\Delta$Param(\%)$\uparrow$ \\
\hline
\multicolumn{6}{c}{\textbf{SSD300}} \\
\hline
Unpruned model& 77.79 & 11.1  & ---       & 49.2 & ---       \\
ITPCC-A~\cite{rostami2025information}      & \underline{77.86} & 6.85  & 38.3\% & 32.5 & 33.9\% \\
ITPCC-B~\cite{rostami2025information}      & 77.06 & 5.08  & 54.2\% & 25.7 & 47.8\% \\
ITPCC-C~\cite{rostami2025information}      & 75.08 & \textbf{3.38}  & 69.5\% & \underline{19.4} &60.6\% \\
\methodname-A(ours)                     & \textbf{78.71} & 5.04 & 54.6\% & 19.8 & 59.8\% \\
\methodname-B(ours)                     & 77.41 & \underline{3.49} & 68.6\% & \textbf{11.4} & 77.4\% \\
\hline
\multicolumn{6}{c}{\textbf{SSD512}} \\
\hline
Unpruned model                        & 80.90 & 46.2  & ---       & 58.5 & ---       \\
HALP~\cite{shen2022structural}                    & 77.42 & \underline{15.4}  & --- & ---  & ---       \\
ITPCC-A~\cite{rostami2025information}      & \underline{81.05} & 31.4 & 32.0\% & 41.8 & 28.5\% \\
ITPCC-B~\cite{rostami2025information}      & 80.45 & 25.6 & 44.6\% & 35.0 & 40.2\% \\
ITPCC-C~\cite{rostami2025information}      & 78.82 & 20.2 & 56.3\% & \underline{28.7} & 50.9\% \\
\methodname~(ours)                     & \textbf{81.43} & \textbf{9.73}  & 78.9\% & \textbf{27.3} & 53.3\% \\
\hline\hline
\end{tabular}
\vspace{-0.1cm}
\end{table}

\begin{table}[t]
\scriptsize
\centering
\caption{Results on DETR for VOC and SPARK datasets.}
\vspace{-0.1cm}
\label{tab:detr_vib}
\setlength{\tabcolsep}{2pt}
\begin{tabular}{lccccc}
\hline\hline
Model & mAP(\%)$\uparrow$ & GFLOP$\downarrow$ & $\Delta$GFLOP(\%)$\uparrow$ & Param(M)$\downarrow$ & $\Delta$Param(\%)$\uparrow$ \\
\hline
\multicolumn{6}{c}{\textbf{PASCAL VOC}} \\
\hline
Unpruned model                          & \textbf{79.3} & 85.0 & ---& 41.2 & ---       \\
\methodname-BF (ours)                    & 77.2 & \textbf{55.0} &   35.3  & \textbf{23.6} & 42.7   \\
\methodname-TF (ours)                    & \underline{78.0} & \underline{60.0} & 29.4 & \underline{26.6} &  35.4   \\
\hline
\multicolumn{6}{c}{\textbf{SPARK}} \\
\hline
Unpruned model                          & \textbf{96.8} & 85.0 & ---       & 41.2 & ---       \\
\methodname-BF (ours)                    & 94.6 & \textbf{56.0} & 34.1   & \textbf{21.7} &   47.3  \\
\methodname-TF (ours)                    & \underline{95.2} & \underline{58.0} &  31.8  & \underline{22.5} &  45.4   \\
\hline\hline
\end{tabular}
\vspace{-0.3cm}
\end{table}
\begin{figure}[t]
  \centering
  \includegraphics[width=0.9\linewidth]{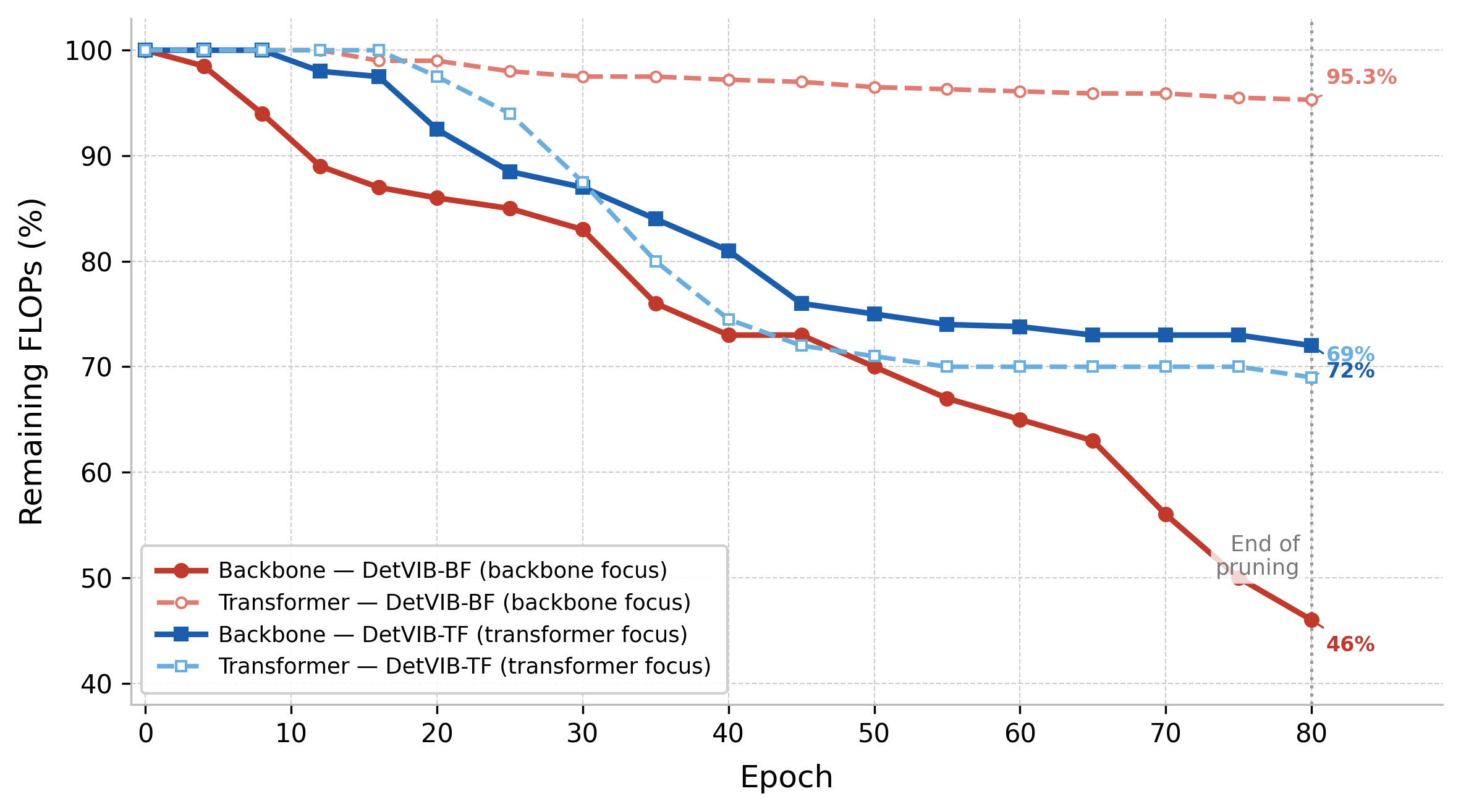}
  \vspace{-0.15cm}
  \caption{Remaining FLOPs (\%) in the backbone (solid) and Transformer (dashed) during the pruning phase for \methodname-BF (red) and \methodname-TF (blue) on PASCAL VOC dataset.}
  \label{fig:flops_evolution}
  \vspace{-0.45cm}
\end{figure}

\vspace{-0.1cm}
\subsection{\methodname~for DETR}
\label{subsec:res_detr}
DETR is a two-component architecture where redundancy can be removed from both the CNN backbone and  the Transformer. To study this, we evaluate two configurations of our method, both of which prune the full architecture but with different emphasis: \methodname-BF ($\lambda_b \gg \lambda_t$) assigns a stronger compression
weight to the backbone, while \methodname-TF ($\lambda_t \gg \lambda_b$) shifts that weight toward the Transformer.
Table~\ref{tab:detr_vib} reports the final accuracy--efficiency trade-off, while Figure~\ref{fig:flops_evolution} tracks how compression unfolds across each component throughout training, together providing a complete picture of the pruning behaviour.

Figure~\ref{fig:flops_evolution} reveals that in \methodname-BF the backbone FLOPs decay aggressively to 46\% while the Transformer remains largely intact at 95.3\%, confirming that a higher $\lambda_b$ drives most of the compression into the CNN layers. Table~\ref{tab:detr_vib} shows, however, that this comes at an accuracy cost: \methodname-BF reaches 77.2 mAP on VOC, 2.1 points below the unpruned baseline (79.3 mAP), suggesting that excessive backbone compression begins discarding spatial features critical for localisation. \methodname-TF mitigates this by distributing compression more evenly, the Transformer drops to 69\% and the backbone settles at 72\%, recovering 0.8 mAP over \methodname-BF (78.0 vs.\ 77.2) while still achieving a meaningful 29.4\% FLOPs reduction. This shows that the Transformer encodes non-negligible redundancy that, when pruned, relieves the backbone from over-compression and leads to a better accuracy--efficiency trade-off. The same behaviour is consistently observed on SPARK: \methodname-BF achieves higher compression (34.1\% FLOPs reduction, 94.6 mAP) while \methodname-TF retains higher accuracy (95.2 mAP, 31.8\% reduction). In both configurations and datasets, pruning consistently initiates in the backbone before propagating to the Transformer, suggesting that the backbone contains more redundancy that the VIB objective can readily identify and remove under the detection supervision.



\label{subsec:analysis}

\subsection{Qualitative Results}
\begin{figure}[!t]
    \centering
    \begin{minipage}[t]{0.4\linewidth}
        \centering
        \textbf{Unpruned Model}
    \end{minipage}
    \hspace{0.05\linewidth}
    \begin{minipage}[t]{0.4\linewidth}
        \centering
        \textbf{Pruned Model}
    \end{minipage}

    \vspace{1pt}

    \begin{subfigure}[t]{0.4\linewidth}
        \centering
        \includegraphics[width=\linewidth]{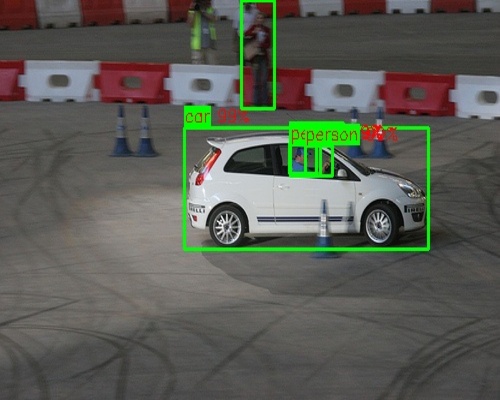}
    \end{subfigure}
    \hspace{0.05\linewidth}
    \begin{subfigure}[t]{0.4\linewidth}
        \centering
        \includegraphics[width=\linewidth]{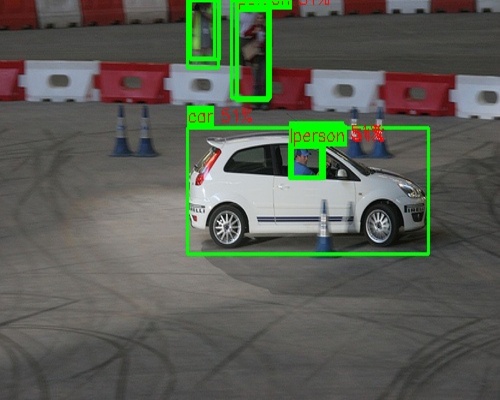}
    \end{subfigure}

    \vspace{1pt}

    \begin{subfigure}[t]{0.4\linewidth}
        \centering
        \includegraphics[width=\linewidth]{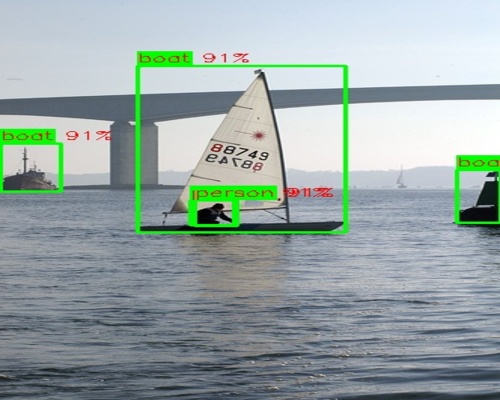}
    \end{subfigure}
    \hspace{0.05\linewidth}
    \begin{subfigure}[t]{0.4\linewidth}
        \centering
        \includegraphics[width=\linewidth]{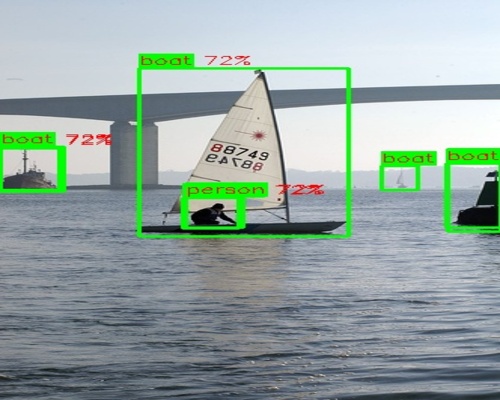}
    \end{subfigure}

    \vspace{1pt}

    \begin{subfigure}[t]{0.4\linewidth}
        \centering
        \includegraphics[width=\linewidth]{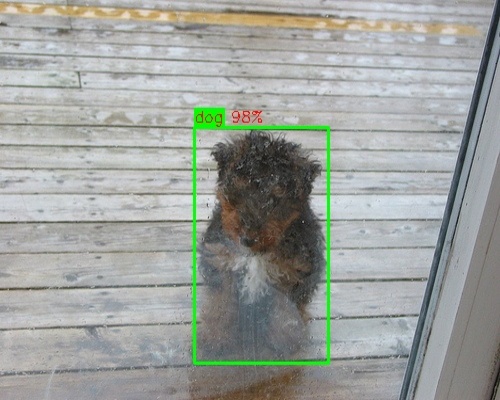}
    \end{subfigure}
    \hspace{0.05\linewidth}
    \begin{subfigure}[t]{0.4\linewidth}
        \centering
        \includegraphics[width=\linewidth]{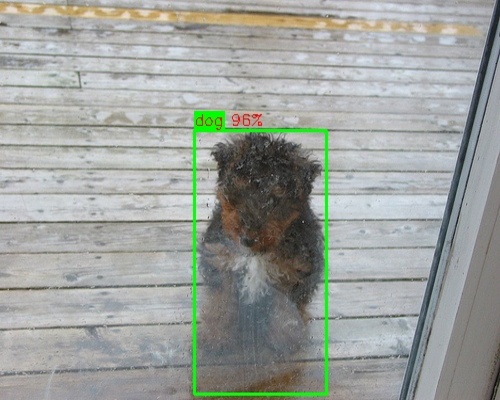}
    \end{subfigure}

    \caption{Object detection results obtained with the unpruned DETR ($85$ GFLOPs) vs. \methodname-TF ($60$ GFLOPs) models.}
    \label{fig:all_images}
    \vspace{-0.4cm}    
\end{figure}

Figure~\ref{fig:all_images} shows representative detection outputs from the
unpruned baseline and the pruned \methodname~variants on VOC dataset.
In several cases, the pruned models produce tighter bounding boxes and
recover objects that the unpruned model missed entirely, suggesting that
the channels removed by \methodname~carried redundant or conflicting information that interfered with precise localisation rather than
contributing to it. This aligns with the quantitative results in
Table~\ref{tab:ssd_vib}, where pruned models occasionally surpass the unpruned baseline in mAP, indicating that
compression under the detection objective does not simply preserve performance but can actively improve it by discarding task-irrelevant information.








\vspace{-0.05cm}
\section{Conclusion}
\label{sec:conslusion}
We presented \methodname, a structured pruning framework for object 
detectors based on the Variational Information Bottleneck. Unlike 
existing methods that derive saliency from a classification proxy, 
\methodname~optimizes unit saliency directly for the detection task, 
ensuring that compression decisions reflect the information 
requirements of detection. Applied to both CNN-based SSD and 
Transformer-based DETR, it consistently outperforms transfer-pruned 
baselines and prior detection pruning methods at comparable 
compression ratios on PASCAL VOC and SPARK datasets, with negligible accuracy 
degradation and occasional improvement over the unpruned baseline. 
For DETR, results further reveal that the Transformer encoder 
contains non-negligible redundancy that VIB-guided pruning can 
effectively identify and remove.
\section{Acknowledgment}
This work was supported by the Luxembourg National Research Fund (FNR)
under the projects C21\allowbreak/\allowbreak IS\allowbreak/\allowbreak
15965298\allowbreak/\allowbreak ELITE and
BRIDGES\allowbreak/\allowbreak 2025\allowbreak/\allowbreak
IS\allowbreak/\allowbreak 19855391\allowbreak/\allowbreak U\allowbreak-\allowbreak ADAPT.
\bibliographystyle{abbrv}
\bibliography{references}

\end{document}